\documentclass[10pt,conference]{IEEEtran}
\usepackage{cite}
\usepackage{amsmath,amssymb,amsfonts}
\usepackage{algorithmic}
\usepackage{graphicx}
\usepackage{textcomp}
\usepackage{xcolor}
\usepackage{balance}
\usepackage{hyperref, xurl}
\usepackage{booktabs}
\usepackage{xcolor}
\usepackage{tcolorbox}
\usepackage{subcaption}

\hypersetup{
    colorlinks=true,
    linkcolor=blue,
    filecolor=magenta,
    urlcolor=blue,
}

\newcommand{\rqanswer}[2]{%
  \vspace{2pt}
  \par\smallskip\noindent\fbox{\parbox{\dimexpr\linewidth-2\fboxsep-2\fboxrule}{%
  \textbf{Answer to #1:} #2}}\par\smallskip}

\def\BibTeX{{\rm B\kern-.05em{\sc i\kern-.025em b}\kern-.08em
    T\kern-.1667em\lower.7ex\hbox{E}\kern-.125emX}}
\begin{document}

\title{

Does One Model Rule Them All? Energy vs. Quality in Image Generation Models

}

\author{
    \IEEEauthorblockN{Md. Masud Mazumder}
    \IEEEauthorblockA{\textit{Dept. of Computer Science} \\
    \textit{University of Manitoba}\\
    Winnipeg, Manitoba, Canada \\
    mazumdmm@myumanitoba.ca}
    
    \and

    \IEEEauthorblockN{Vahab Khoshdel}
    \IEEEauthorblockA{\textit{Dept. of Electrical and Computer Engineering} \\
    \textit{University of Manitoba}\\
    Winnipeg, Manitoba, Canada \\
    Vahab.Khoshdel@umanitoba.ca}
    
    \and
    
    \IEEEauthorblockN{Shaiful Chowdhury}
    \IEEEauthorblockA{\textit{Dept. of Computer Science} \\
    \textit{University of Manitoba}\\
    Winnipeg, Manitoba, Canada \\
    Shaiful.Chowdhury@umanitoba.ca}
}

\maketitle

\begin{abstract}
    Image generation models are usually chosen for their output quality, while their energy consumption is rarely reported and often approximated by proxies such as floating-point operations (FLOPs). Even measured values depend on how they are obtained. It therefore remains unclear whether such proxies reflect energy, how energy trades off against quality across models, and whether these comparisons hold under different measurement choices. In this paper, we conduct a controlled experiment on five image generation models from three families (AE, VAE, DCGAN, WGAN-GP, and DDPM), measuring training and inference energy with two tools under two training budgets (a fixed number of epochs and a quality target), and compare the models by quality per joule (QpJ). We find that energy differs most between networks, while the training paradigm adjusts it within a shared network. Parameter counts fail to rank the models by energy, and FLOPs rank them correctly but overstate the differences, whereas training time tracks energy on the same hardware. DCGAN achieves the highest QpJ in every setting, whereas DDPM, despite the best output quality, has up to 18$\times$ lower QpJ. The order of the others depends on the training budget and on which phases are counted. We recommend reporting energy with its measurement tool, the phases it covers, and the training budget, and choosing the least energy-intensive model that meets the required quality.
\end{abstract}


\section{Introduction}
\label{sec:introduction}

The energy demand of AI is growing fast. According to the International Energy Agency (IEA)~\cite{iea2026keyquestions}, electricity demand from data centers rose by 17\% in 2025, more than five times faster than overall global demand, while demand from AI-focused data centers grew by 50\%. The IEA expects total data center electricity use to roughly double, from 485~TWh in 2025 to 950~TWh in 2030~\cite{iea2026keyquestions}. Generative models are among the most energy-intensive AI workloads~\cite{luccioni2024power, de2023growing}. Training GPT-3, for example, consumed an estimated 1,287~MWh~\cite{patterson2021carbon}, and training BLOOM consumed 433~MWh~\cite{luccioni2023estimating}. Among the generative tasks Luccioni et al.~\cite{luccioni2024power} compared, image generation was the most energy-intensive. It consumed more than 60 times the energy of text generation per inference, and the least efficient image generation model they tested used nearly 522 full smartphone charges per image.
%

Choosing a model for image generation should therefore be an engineering decision with energy cost, yet it is usually made on output quality alone~\cite{schwartz2020green, castano2023exploring}.
Moreover, research on image generators has pursued architectural improvements and output quality~\cite{radford2015unsupervised, gulrajani2017improved, dhariwal2021diffusion}, typically measured by the Fr\'echet Inception Distance (FID)~\cite{heusel2017gans}. Researchers mostly optimize accuracy rather than efficiency~\cite{schwartz2020green}, and most research reports neither energy nor carbon emissions~\cite{henderson2020towards}. Even controlled comparisons measure computational budget rather than energy~\cite{lucic2018gans}.

Efficiency, when compared at all, is usually expressed through proxies such as floating-point operations (FLOPs), parameter counts, and runtime~\cite{schwartz2020green, dehghani2021efficiency, desislavov2023trends}, and footprint studies often estimate energy from runtime and a fixed power draw~\cite{strubell2019energy, luccioni2023estimating}. FLOPs are expected to track energy because they count the work performed~\cite{schwartz2020green}, yet measurements show they do so only within one architecture family, not across architectures~\cite{henderson2020towards}, and not consistently across tasks~\cite{barba2026beyond}. Whether any of these proxies track the energy of image generation models is therefore unclear. Measured values, moreover, are hard to compare across studies because they depend on the measurement tool~\cite{jay2023experimental}, on what is counted~\cite{elsworth2025measuring}, and on when training stops. Overall, the trade-off between energy and quality in image generation models has not been measured under controlled conditions.


In this paper, we address these gaps through a controlled experiment. We study five image generation models (AE, VAE, DCGAN, WGAN-GP, and DDPM) from three popular model families, with four sharing the same network backbone. We train each on the CelebA dataset~\cite{liu2015celeba} under identical conditions and two training budgets: a fixed budget of 30 epochs and a quality target that trains each model until its FID first reaches 50. To examine the measurement choices above, we measure CPU, RAM, and GPU energy separately for training and inference with two tools, Native, our own lightweight reader of the hardware energy counters (Intel RAPL and NVIDIA NVML), and CodeGreen~\cite{codegreen}, and we report energy under three scopes: training only, training plus periodic quality checks, and training plus final sampling. We then compare the measured energy with three common proxies: parameter counts, FLOPs, and training time. Finally, we compare the models by quality per joule (QpJ), the output quality a model delivers per joule of energy, taking quality as $1/\mathrm{FID}$. We ask three research questions (RQs):

\begin{description}
    \item[RQ1] How much energy does each model consume?

    \textit{The AE consumes the least training energy, and DDPM 31$\times$ as much. At inference, DDPM consumes about 8,500$\times$ as much energy per image as AE.}

    \item[RQ2] Do common proxies (parameter counts, FLOPs, and training time) track energy across models?

    \textit{Parameter counts fail to rank the models by energy. FLOPs rank them correctly but overstate DDPM's energy relative to the AE by more than fivefold. Training time tracks energy closely, because average power varies by at most 4\% across models.}

    \item[RQ3] How do the models compare in quality per joule, and how robust is the ranking?

    \textit{DCGAN has the highest QpJ under both training budgets and in every energy scope, whereas DDPM, despite the best FID, has up to 18$\times$ lower QpJ. The ranking of the other models shifts with budgets and scopes, because QpJ falls as training continues.}
\end{description}

Our contributions are fourfold. First, we provide controlled measurements of the training and inference energy of five image generation models. Second, we show that common proxies differ in reliability, with parameter count being the worst, FLOPs overstating, and training time being the closest on the same hardware. Third, we show that the best-quality model is not the most efficient and that characterizing QpJ is meaningful only at a stated training budget. Fourth, based on these findings, we recommend choosing the least energy-intensive model that meets an application's quality requirement and reporting energy with its measurement tool, energy scope, and training budget. Our replication package is available at~\href{https://github.com/SQMLab/Quality-Per-Joule}{https://github.com/SQMLab/Quality-Per-Joule}.
\section{Background and Related Work}
\label{sec:background_and_related_work}

This section provides a background on image generation models and reviews relevant studies to motivate our work.

\subsection{Background}
\label{sec:background}

\subsubsection{Generative models and their families}
\label{sec:models}

Generative models are neural networks that learn from examples to produce new samples resembling them. They are grouped into families by how they learn and generate, and these differences largely determine computational cost. We study five models from three popular families. The \emph{Autoencoder} (AE)~\cite{hinton2006reducing} and the \emph{Variational Autoencoder} (VAE)~\cite{kingma2013auto} compress an image into a short code and reconstruct it; the VAE's code is probabilistic, allowing new images to be sampled. DCGAN~\cite{radford2015unsupervised} and WGAN-GP~\cite{gulrajani2017improved} are \emph{Generative Adversarial Networks} (GANs)~\cite{goodfellow2014generative}, which train a generator against a discriminator that tells whether generated images are real. A \emph{Denoising Diffusion Probabilistic Model} (DDPM)~\cite{ho2020denoising} generates an image by removing noise over many steps, typically 1,000. Faster samplers such as DDIM~\cite{song2020denoising} reuse the trained network but skip most of these steps; we sample DDPM with 100 DDIM steps (DDIM-100) throughout. The first four models, which we call \emph{single-pass}, produce an image in one pass through the network, whereas DDPM needs one pass per step.

\subsubsection{Training and inference}

Like other machine learning models, a generative model involves two phases: training and inference. Training searches for the weights that make the model good at its task, typically over many full passes through the dataset, called \emph{epochs}. Inference uses the trained weights to produce new data. Training is expensive but happens once, whereas inference costs far less per sample but is repeated for every sample generated. Over many requests, the cumulative cost of inference can therefore exceed that of training.

\subsubsection{Measuring quality}

Unlike a classifier, a generative model has no correct output to check against. So, its quality is judged by how closely its images resemble real ones. The standard metric is the Fr\'echet Inception Distance (FID)~\cite{heusel2017gans}, which passes real and generated images through a pretrained image-classification network, Inception-v3~\cite{szegedy2016rethinking}, and compares the statistics of the resulting features. A lower FID means the generated images are closer to real ones and of good quality. Computing FID requires generating thousands of images, so evaluation itself consumes energy.

\subsubsection{Execution time and energy}
Energy is the product of power and time: a device drawing $P$ watts for $t$ seconds consumes $E = P \times t$ joules. Reducing execution time therefore does not guarantee lower energy consumption. A program can run faster by using more of the hardware, which raises its power draw; if power rises more than time falls, energy increases~\cite{chowdhury2019greenscaler}. Execution time thus tracks energy only when power stays roughly constant, an assumption behind many footprint estimates~\cite{luccioni2023estimating, strubell2019energy}.




\subsection{Related Work}
\label{sec:related_work}

Software energy consumption attracted substantial research interest, given its implications for the sustainability of modern computing~\cite{chowdhury2018exploratory,cruz2019catalog, chowdhury2016client, henderson2020towards, chowdhury2019greenbundle, chowdhury2016characterizing, codegreen, georgiou2022green}. 
Strubell et al.~\cite{strubell2019energy} first drew wide attention to the energy cost of deep learning, and generative AI has since become a main driver of AI's energy demand~\cite{de2023growing}. Its energy, however, has been studied by task or by service. Luccioni et al.~\cite{luccioni2024power} compared inference energy across ten tasks and found image generation to be the most energy-intensive, while Berthelot et al.~\cite{berthelot2024estimating} found that inference dominates the yearly energy of a Stable Diffusion service. None of these studies compares image generation models under identical conditions, covers both training and inference, or relates energy to output quality.

Studies that compare image generation models, in turn, rarely measure energy. They compare models on output quality and express cost through proxies: diffusion models overtook GANs through lower FID~\cite{dhariwal2021diffusion}, while their cost is discussed as the number of sampling steps~\cite{song2020denoising}. The same holds beyond image generation. Most research reports no energy at all~\cite{henderson2020towards}, and efficiency is commonly expressed through FLOPs, parameter counts, or runtime~\cite{schwartz2020green, dehghani2021efficiency}. FLOPs have even been used to estimate inference energy~\cite{desislavov2023trends}, and runtime, multiplied by a fixed power value, to estimate training footprints~\cite{strubell2019energy, luccioni2023estimating}.

Whether these proxies reflect energy, however, is debated. Schwartz et al.~\cite{schwartz2020green} recommended FLOPs as a measure of model computation, whereas Dehghani et al.~\cite{dehghani2021efficiency} warned that cost indicators can disagree. Evidence suggests both views hold in different settings: within an architecture family, FLOPs closely track energy as model size varies, but across architectures or tasks, this relationship weakens or disappears~\cite{henderson2020towards, barba2026beyond}. Other proxies have limitations: runtime-based estimates assume constant power~\cite{strubell2019energy, luccioni2023estimating}, while similar parameter counts can hide substantial differences in computational work~\cite{schwartz2020green}. However, this evidence comes from classifiers and language models. Image generators present a less explored case, differing in both architecture and training and generation procedures, from adversarial training of two networks to repeated denoising passes. To our knowledge, no study has examined whether these proxies track image generation energy, making direct measurement necessary for comparison.


A comparison based on measured energy first needs a common basis, which prior work sets in one of two ways. Lucic et al.~\cite{lucic2018gans} fixed the computational budget and showed that GAN rankings change with it, whereas training benchmarks such as DAWNBench~\cite{coleman2017dawnbench} and MLPerf~\cite{mattson2020mlperf} fix a quality target and measure the time to reach it. Neither measures energy, and we use both designs with energy as the cost. The measured values must also be comparable. Henderson et al.~\cite{henderson2020towards} therefore proposed a reporting framework, yet published footprints still report individual models, each measured in its own method and boundaries~\cite{patterson2021carbon, luccioni2023estimating}. A measured value also depends on the tool~\cite{jay2023experimental}, on what is counted~\cite{elsworth2025measuring}, and on when training stops. To our knowledge, the effect of these choices on a comparison of image generation models has not been examined.

\emph{Prior work thus leaves three questions open: how much energy image generation models consume, whether common proxies reflect that energy, and how the models compare once quality is weighed against energy. We address them through a controlled comparison of five models, measuring training and inference energy under a fixed budget and a quality target.}
\section{Experimental Setup}
\label{sec:experimental-setup}

\begin{figure}[!ht]
  \centering
  \includegraphics[width=\linewidth]{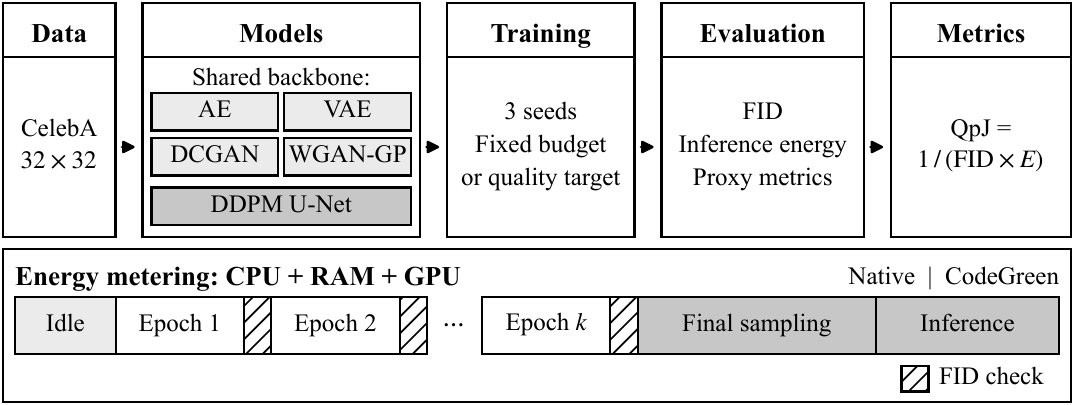}
  \caption{Experimental design overview. Top: models trained on CelebA ($32\times32$) under a fixed budget or quality target and evaluated for FID, energy, and proxies; FID and energy are combined into QpJ. Bottom: segment-based CPU, RAM, and GPU energy metering; one measurement tool per run; covers idle baseline, epochs, FID checks, sampling, and inference.}
  \label{fig:methodology}
\end{figure}

In this section, we describe our experimental design and how we compare the energy consumption and output quality of the five image generation models, as summarized in Figure~\ref{fig:methodology}.

\subsection{Dataset and Controlled Factors}
\label{sec:dataset}

We use the CelebA dataset~\cite{liu2015celeba} with its official splits (162,770 training and 19,962 test images). Images are center-cropped to $178 \times 178$ pixels to keep the face, resized to $32 \times 32$, the resolution of both network architectures, and scaled to $[-1, 1]$, the output range of the generators and the data range assumed by DDPM~\cite{ho2020denoising}.

We hold the following factors constant: preprocessing, batch size (32), numerical precision (FP32), cuDNN autotuning (disabled), hardware (one machine), and evaluation protocol. Every configuration is run with three seeds: $\{42, 1337, 2026\}$, and we report the mean and standard deviation across seeds. One epoch is one pass over training images for every model. A WGAN-GP generator step consumes $n_\text{critic} = 5$ batches, so WGAN-GP takes fewer steps per epoch than other models but sees the same amount of data.

\subsection{Model Architecture}
\label{sec:model_architecture}

Architecturally, the original AE and VAE used fully connected networks evaluated on small grayscale images such as MNIST~\cite{hinton2006reducing, kingma2013auto}. Like Ghosh et al.~\cite{ghosh2019variational}, we replace them with a convolutional network. Specifically, AE, VAE, DCGAN, and WGAN-GP share the DCGAN backbone of Radford et al.~\cite{radford2015unsupervised} at $32 \times 32$ resolution. Its generator serves as the AE and VAE decoder and as both GANs' generators, and a mirrored convolutional encoder serves as the AE and VAE encoder, the DCGAN discriminator, and the WGAN-GP critic. The only architectural change is that the WGAN-GP critic uses layer normalization instead of batch normalization, as Gulrajani et al.~\cite{gulrajani2017improved} recommend, because the gradient penalty is defined per sample. The four models therefore share the same convolutional layers and differ only in the output layer of the encoder, discriminator, or critic, which explains their different parameter counts in Table~\ref{tab:models}. Their energy differences thus reflect the training paradigm rather than the network. DDPM, however, needs a network that maps a noisy image to a noise estimate of the same size, whereas the GAN backbone maps a latent vector to an image. We therefore adopt the CIFAR-10 U-Net of Ho et al.~\cite{ho2020denoising}. A plain AE, in turn, defines no sampling distribution, so, following Ghosh et al.~\cite{ghosh2019variational}, we fit a full-covariance Gaussian to the latent codes of the training set and decode samples drawn from it, counting the fitting energy as the training energy.

For each of the five models, we adopt the objective from their original paper (Table~\ref{tab:models}) and use the Adam optimizer for all the models. We depart from the original papers only in two documented ways. First, all models use a batch size of 32, so that batch size is not a confounding factor. Second, DDPM's exponential moving average (EMA) of the weights uses a warm-up, with decay $\min\bigl(0.9999, \tfrac{1+n}{10+n}\bigr)$ at step $n$. Ho et al.~\cite{ho2020denoising} trained for 800k steps, over which the share of the random initialization in the EMA becomes negligible. In our much shorter runs, a fixed decay of 0.9999 would leave over a third of it in the averaged weights after two epochs.

\begin{table*}[t]
  \centering
  \caption{Objectives and optimizers from the original papers (departures in Section~\ref{sec:model_architecture}) and computational cost. FLOPs are per training step (batch size 32; for WGAN-GP, $n_\text{critic}=5$) and per generated image (for DDPM, DDIM-100).}
  \label{tab:models}
  \resizebox{\linewidth}{!}{%
  \begin{tabular}{p{0.09\linewidth} p{0.28\linewidth} p{0.28\linewidth} r r r}
    \toprule
    Model & Objective & Optimizer & Params (M) & GFLOPs/step & GFLOPs/image \\
    \midrule
    AE      & Summed squared error & Adam, lr $2{\times}10^{-4}$, $\beta = (0.5, 0.999)$ & 2.37 & 6.90 & 0.036 \\
    VAE     & Gaussian NLL ($\sigma^2 = 0.5$) + KL & Adam, lr $2{\times}10^{-4}$, $\beta = (0.5, 0.999)$ & 2.89 & 7.00 & 0.036 \\
    DCGAN   & Non-saturating BCE & Adam, lr $2{\times}10^{-4}$, $\beta = (0.5, 0.999)$ & 1.85 & 13.46 & 0.036 \\
    WGAN-GP & Wasserstein + GP ($\lambda = 10$), $n_\text{critic} = 5$ & Adam, lr $10^{-4}$, $\beta = (0, 0.9)$ & 1.85 & 79.55 & 0.036 \\
    DDPM    & $\epsilon$-prediction MSE, $T = 1000$, linear $\beta_t$ & Adam, lr $2{\times}10^{-4}$, 5k-step warm-up, gradient clipping 1.0, EMA 0.9999 & 35.75 & 1,194.37 & 1,244.37 \\
    \bottomrule
  \end{tabular}}
\end{table*}

\subsection{Training Budgets}
\label{sec:training_budgets}

We train each model under two training budgets, which differ in when training stops. \emph{i) Fixed budget:} every model trains for 30 epochs. \emph{ii) Quality target:} each model trains until its FID first reaches a target value, following the time-to-accuracy methodology of DAWNBench~\cite{coleman2017dawnbench} and MLPerf~\cite{mattson2020mlperf}, with energy in place of time. Because a model may never reach a given quality, we cap training at 100 epochs. Of the candidate targets of 30, 40, 50, and 60, we chose 50, the lowest that every model reached within the cap.

Under the quality target, we compute FID after each epoch. To keep these checks affordable, we compute them on 5,000 generated images against the 50,000-image reference statistics (Section~\ref{sec:evaluation}). Because FID is biased upward at small sample sizes~\cite{chong2020effectively}, these periodic values are not directly comparable to the final 10,000-sample FID. Since checks occur only once per epoch, a model usually crosses the target between two checks. For each seed, we also estimate the training energy at exactly the target by linearly interpolating cumulative training energy between the last check above the target and the first check at or below it.


\subsection{Energy Measurement}
\label{sec:energy_measurement}

Power meters measure energy most accurately but require costly instrumentation~\cite{hindle2014greenminer, chowdhury2019greenscaler}, so researchers often use software tools that read on-chip counters instead (RAPL~\cite{david2010rapl} for CPU and RAM, NVML~\cite{nvml} for GPU). We use two such tools: \textit{i) \textbf{Native:}} our lightweight reader, which polls the counters every 0.05~s to prevent wraparound, with less than 1\% CPU-core overhead; \textit{ii) \textbf{CodeGreen}~\cite{codegreen}:} which reads them through its own backend. Each run uses one tool, so tools never measure each other's overhead, and total energy equals the sum of CPU, RAM, and GPU energy.

Each run is divided into segments (Figure~\ref{fig:methodology}): a 60~s idle baseline, training (one segment per epoch), periodic FID checks (quality target only), final sampling, and an inference benchmark, which generates at least 1,000 images, in batches of 250, for at least 30~s. We report gross energy rather than net energy, which subtracts idle power over each segment's duration (Section~\ref{sec:consistency} explains why).


 

\subsection{Evaluation}
\label{sec:evaluation}
 
\paragraph{Image quality} We compute FID~\cite{heusel2017gans} from Inception-v3 features of 10,000 generated images (the minimum recommended by its reference implementation) against the statistics of 50,000 randomly selected CelebA training images following Ho et al.~\cite{ho2020denoising}. Because all models use the same sample sizes, the sample-size bias of FID affects them equally. Each periodic check measures image generation and FID computation, whereas the final sampling only measures generation; the reference statistics, computed once, are not measured.
 
 
\paragraph{Computational cost} We report each model's parameter count and FLOPs per training step and per generated image (Table~\ref{tab:models}), which RQ2 compares, together with training time, against measured energy. FLOPs are measured with \texttt{torch.utils.flop\_counter} at the operator level. Because they are fixed properties of each configuration, they are identical across seeds and measurement tools.

\subsection{Quality per Joule}
\label{sec:metrics}

To summarize quality and energy in one value, we define quality per joule (QpJ) as
\begin{equation}
  \mathrm{QpJ}_s = \frac{1}{\mathrm{FID} \times E_s}
  \label{eq:qpj}
\end{equation}
where quality is $1/\text{FID}$ and $E_s$ is the energy for scope $s$: training (T), training plus periodic FID checks (T+E), or training plus final sampling (T+S). A higher QpJ therefore indicates a better model considering both quality and energy use. QpJ is always defined, as neither FID nor energy can be zero in practice. QpJ, however, has two limitations. It has no quality floor, so we use it only to rank models that meet a required quality and also report raw energy and FID. Equal weighting of FID and energy is a choice, so we test the weight $k$ in $1/(\mathrm{FID}^k \times E_s)$ and report the range over which our conclusions hold.

\subsection{Hardware and Run Isolation}
\label{sec:hardware}

We run all experiments on a single workstation with an Intel Core i7-9700K CPU, 32~GB of RAM, and an NVIDIA GeForce RTX 2080 SUPER GPU (250~W power limit), using PyTorch 2.7.1 with CUDA 11.8 on Ubuntu 22.04. Before each experiment suite, we close all non-essential applications to minimize background energy use.

Each (model, seed) run executes in a separate process, so no memory or GPU state carries over, and a 120~s cooldown between runs lets GPU temperature and clocks return to idle. Each run records its configuration and environment, and runs with differing result-affecting settings are never combined.
\section{Results}
\label{sec:results}

In this section, we answer our research questions, reporting energy as the mean $\pm$ standard deviation over three seeds and FID computed on 10,000 generated images. All values reported here, including those derived from tables, can be reproduced with the notebook in our replication package.

\subsection{Measurement Consistency}
\label{sec:consistency}

Before answering the RQs, we check whether our conclusions depend on the measurement tool. We therefore pair each energy measurement (training, periodic FID checks, final sampling, and inference) between Native and CodeGreen runs and compute their correlation. The readings of the two tools show high correlation (Pearson $r > 0.99$; Kendall's $\tau = 0.91$, $p < 10^{-42}$), and the tools rank the five models identically by energy and by QpJ, under both training budgets and in every energy scope. Absolute values, in contrast, depend on the tool: depending on the model, CodeGreen reports 18--24\% more energy per training step than Native. Net energy is less robust, because CodeGreen's idle baseline (75--103~W vs. 22--36~W for Native) removes 36--55\% of the training energy, against 13--22\% for Native. We therefore report gross energy, and because both tools agree on every ranking, we report values from Native in the rest of the paper.

\subsection{RQ1: Energy Consumption per Model}
\label{sec:rq1}

To answer RQ1, we rely on the fixed training budget of 30 epochs for all models, which ensures energy differences reflect model-specific costs. Table~\ref {tab:rq1} reports training, its split across CPU, RAM, and GPU, and inference energy per model.

\begin{table}[!ht]
  \centering
  \caption{Energy under the fixed budget (Native, gross; mean $\pm$ std over three seeds). Training over 30 epochs and its split across CPU, RAM, and GPU; inference per 1,000 images.}
  \label{tab:rq1}
  \resizebox{\linewidth}{!}{%
  \begin{tabular}{l r c r}
    \toprule
    Model   & Training (kJ)        & CPU/RAM/GPU (\%) & Inference (J)     \\
    \midrule
    AE      & $101.5 \pm 2.4$      & 39.2 / 0.41 / 60.4   & $2.30 \pm 0.01$   \\
    VAE     & $104.7 \pm 0.5$      & 40.1 / 0.42 / 59.5   & $2.29 \pm 0.01$   \\
    DCGAN   & $149.4 \pm 2.3$      & 38.9 / 0.40 / 60.8   & $2.27 \pm 0.03$   \\
    WGAN-GP & $191.9 \pm 3.1$      & 40.7 / 0.44 / 58.8   & $2.25 \pm 0.08$   \\
    DDPM    & $3{,}140.2 \pm 10.5$ & 18.4 / 0.39 / 81.2   & $19{,}454 \pm 19.28$ \\
    \bottomrule
  \end{tabular}}
\end{table}

Training energy differs modestly among models that share the backbone network (AE, VAE, DCGAN, and WGAN-GP), but by an order of magnitude once the network changes (DDPM). Within the same network, the training method alone changes the cost by up to 1.9$\times$: DCGAN trains a discriminator alongside its generator and needs 1.5$\times$ the energy of AE, and WGAN-GP adds five critic updates with a gradient penalty to every generator step and needs 1.3$\times$ the energy of DCGAN. DDPM, which differs in network and training method, needs 31$\times$ the energy of AE. The training energy cost therefore reflects the complexity of the training paradigm and the network. The models also differ in where the energy goes. The GPU accounts for 81\% of DDPM's training energy but only 59--61\% for the shared-backbone models, with the CPU taking most of the rest and RAM less than 0.5\%. The small models thus appear to leave the GPU partly idle.

At inference, the training method no longer matters. The cost depends only on the network and on how many times it runs per image. The four single-pass models share one network and need nearly the same energy, about 2.3~J per 1,000 images. DDPM instead runs its larger U-Net 100 times per image with DDIM-100 and needs about 8,500$\times$ the energy of the AE.

\rqanswer{RQ1}{Within a shared network, training energy depends on the training paradigm, while inference energy barely differs. The largest differences arise between architectures: DDPM consumes 31$\times$ the AE's training energy and approximately 8,500$\times$ its inference energy. Thus, model architecture largely determines energy consumption during both training and inference.}

\subsection{RQ2: Proxies for Energy}
\label{sec:rq2}

To answer RQ2, we compare each model's training energy under the fixed budget with three common proxies: parameter count, training FLOPs, and training time. Table~\ref{tab:proxies} expresses all four relative to the AE, so a proxy that tracks energy would match the energy column.

\begin{table}[!ht]
  \centering
  \caption{Training energy and its proxies relative to the AE (fixed budget; Native; mean over three seeds). Training FLOPs are FLOPs per step (Table~\ref{tab:models}) times the number of steps.}
  \label{tab:proxies}
  \begin{tabular}{l r r r r}
    \toprule
    Model & Energy & Params & FLOPs & Time \\
    \midrule
    AE      & 1.00    & 1.00  & 1.00   & 1.00   \\
    VAE     & 1.03    & 1.22  & 1.01   & 1.06   \\
    DCGAN   & 1.47    & 0.78  & 1.95   & 1.45   \\
    WGAN-GP & 1.89    & 0.78  & 2.31   & 1.93   \\
    DDPM    & 30.94   & 15.10 & 173.21 & 31.10  \\
    \bottomrule
  \end{tabular}
\end{table}

Parameter counts are the worst of the three proxies, failing even to rank the models correctly. The two GANs have the fewest parameters, yet they are the most expensive shared-backbone models, and DDPM has 15$\times$ the parameters of the AE but consumes 31$\times$ its energy. Parameter counts therefore overestimate the energy of VAE and underestimate that of others (i.e., the DDPM). They fail because they measure a model's size, not the work it performs. For example, the GANs update two networks per step, WGAN-GP updates its critic five times, and the computation per parameter varies widely between models (Table~\ref{tab:models})~\cite{schwartz2020green}.

FLOPs, however, do better, ranking the five models in the same order as energy, but they do not predict how much more energy a model consumes. DDPM requires 173$\times$ the FLOPs of AE for only 31$\times$ the energy, indicating FLOPs overstate its relative cost by more than fivefold. At inference, they overstate it about fourfold (about 34,000$\times$ the FLOPs per image for 8,500$\times$ the energy; Tables~\ref{tab:models} and~\ref{tab:rq1}). This difference reflects how much each model uses the GPU. The shared-backbone models achieve an estimated 15--21\% of the GPU's peak FP32 throughput\footnote{Utilization = $N F_\mathrm{step} / (t_\mathrm{T} \cdot 11.15~\mathrm{TFLOPS})$: training steps times FLOPs per step, over training time times the GPU's FP32 peak~\cite{techspot2080super}.}, whereas DDPM achieves about 87\%. Therefore, each FLOP of a small model costs four to six times as much energy (73--98 versus 17~pJ).

Because the small models perform fewer operations per second without drawing less power, energy follows running time rather than operations. This makes training time the most reliable of the three proxies. Average power, training energy divided by training time, differs by at most 4\% across models (163 to 170~W; see the replication package). This near-constant total hides a shift between components: the GPU accounts for about 60\% of the energy of the small models but 81\% for DDPM, and the CPU for about 40\% against 18\% (Table~\ref{tab:rq1}). Time, however, depends on the hardware~\cite{schwartz2020green}, so it serves as a proxy only for comparisons on the same machine.

\rqanswer{RQ2}{Parameter counts fail to rank the models by energy. FLOPs rank them correctly but overstate the energy differences between them, because lightweight models reach a much lower share of the GPU's peak throughput. Training time tracks energy most closely, because power stays nearly constant across models. Energy thus follows how long the hardware runs rather than how much a model computes.}

\subsection{RQ3: Quality per Joule}
\label{sec:rq3}

The energy requirements for the models in both training budgets differ widely, as shown in Tables~\ref{tab:rq1} and ~\ref{tab:rq3}. Image quality also varies across models (Table~\ref{tab:rq3}). The most expensive model, DDPM, produces the best images, followed by DCGAN and WGAN-GP, while AE and VAE lag far behind. This raises the question of how much quality each model delivers for the energy it consumes.


\begin{table*}[!ht]
  \centering
  \caption{FID, energy-to-target, and QpJ ($\times 10^{-7}$; higher is better) under both training budgets (Native, gross; mean $\pm$ std over three seeds). Energy scopes: T = training, E = periodic FID checks (quality target only), S = final sampling of 10,000 images. The quality target stops at the first epoch with 5,000-sample FID $\le 50$; FID is the final 10,000-sample FID.}
  \label{tab:rq3}
  \resizebox{\linewidth}{!}{%
  \begin{tabular}{l r r r r r r r r r}
    \toprule
    & \multicolumn{3}{c}{Fixed budget (30 epochs)} & \multicolumn{6}{c}{Quality target (FID $\le 50$)} \\
    \cmidrule(lr){2-4} \cmidrule(lr){5-10}
    Model & FID & QpJ\textsubscript{T} & QpJ\textsubscript{T+S} & Epochs & Energy\textsubscript{T} (kJ) & FID & QpJ\textsubscript{T} & QpJ\textsubscript{T+E} & QpJ\textsubscript{T+S} \\
    \midrule
    AE      & $42.81 \pm 0.54$ & $2.30 \pm 0.08$ & $2.30 \pm 0.08$ & $6.7 \pm 1.5$  & $22.6 \pm 5.2$   & $48.26 \pm 1.09$ & $9.53 \pm 2.32$ & $6.26 \pm 1.50$   & $9.52 \pm 2.32$  \\
    VAE     & $50.44 \pm 0.16$ & $1.89 \pm 0.00$ & $1.89 \pm 0.00$ & $37.0 \pm 8.0$ & $129.4 \pm 28.0$ & $48.89 \pm 0.61$ & $1.63 \pm 0.37$ & $1.09 \pm 0.24$   & $1.63 \pm 0.37$  \\
    DCGAN   & $11.43 \pm 0.31$ & $5.86 \pm 0.07$ & $5.86 \pm 0.07$ & $2.0 \pm 0.0$  & $9.7 \pm 0.1$    & $37.69 \pm 2.09$ & $27.28 \pm 1.52$& $20.15 \pm 1.16$   & $27.21 \pm 1.53$ \\
    WGAN-GP & $20.76 \pm 0.34$ & $2.51 \pm 0.03$ & $2.51 \pm 0.03$ & $7.3 \pm 0.6$  & $47.0 \pm 3.9$   & $45.32 \pm 0.63$ & $4.71 \pm 0.43$ & $3.71 \pm 0.34$   & $4.71 \pm 0.43$  \\
    DDPM    & $5.88 \pm 0.29$  & $0.54 \pm 0.03$ & $0.51 \pm 0.03$ & $2.0 \pm 0.0$  & $208.3 \pm 2.6$  & $16.32 \pm 0.95$ & $2.95 \pm 0.14$ & $1.50 \pm 0.07$   & $1.53 \pm 0.07$  \\
    \bottomrule
  \end{tabular}}
\end{table*}

\begin{figure}[!ht]
  \centering
  \includegraphics[width=0.95\linewidth]{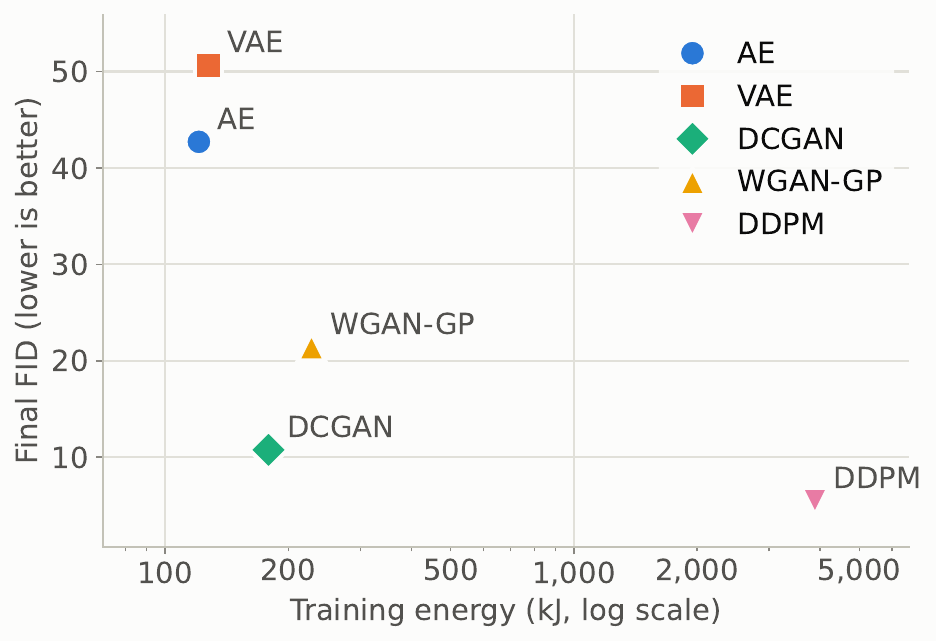}
  \caption{FID vs. energy under the fixed budget of 30 epochs.}
  \label{fig:fid_vs_energy}
\end{figure}

To answer this question, we first look at the fixed budget (Table~\ref{tab:rq3}), where all models train for 30 epochs. Under equal training, the best images do not come with the best trade-off. DDPM nearly halves DCGAN's FID but consumes 21$\times$ its training energy, so DCGAN achieves the highest QpJ and DDPM the lowest, about $1/11$ of DCGAN's. Some comparisons do not even depend on how QpJ weighs quality against energy: VAE and WGAN-GP are dominated by AE and DCGAN, respectively, which consume less energy and achieve a lower FID (Figure~\ref{fig:fid_vs_energy}). Equal training therefore leaves the models at very different levels of quality.

To compare the models at a common quality instead, we train each model until its FID first reaches a fixed target of 50 (Section~\ref{sec:training_budgets}). All five models reach the target in every run, and the conclusion remains the same: DCGAN gets there with the least energy and achieves the highest QpJ ($20$--$27 \times 10^{-7}$\,J$^{-1}$) in every energy scope. The order of the other models, however, changes in both energy and QpJ. The VAE improves slowly, requiring 29 to 45 epochs, so it moves from the second-cheapest model under the fixed budget to the second most expensive. Because FID is checked only once per epoch, models that cross the target early overshoot it the most. DCGAN and DDPM, for example, both reach the target after two epochs, at FIDs of about 37--41 and 17--19, respectively. We therefore compute each model's training energy at exactly FID 50, interpolated as described in Section~\ref{sec:training_budgets}. DCGAN remains the cheapest, while AE and WGAN-GP need about 3$\times$ and 6$\times$ as much training energy as DCGAN, DDPM 16$\times$, and the VAE 19$\times$, making the VAE the most expensive. Matching quality also exposes the cost of evaluation, which weighs most on DDPM. Its periodic checks nearly double its training energy, halving its QpJ when counted (T+E), whereas the checks lower the single-pass models' QpJ by only a fifth to a third. Counting the final sampling (T+S) has the same effect: it halves DDPM's QpJ but leaves those of the single-pass models unchanged, putting DDPM about 18$\times$ below DCGAN. DCGAN thus leads under both budgets, but the models behind it do not keep their order.

To test whether DCGAN's lead depends on how QpJ weighs quality against energy, we vary the weight $k$ of quality (Section~\ref{sec:metrics}), where weight $k$ means a 1\% improvement in FID counts about as much as $k$\% energy saving. DCGAN leads for any $k$ from 0.3 to 3.7, so it is the best choice for anyone willing to pay between 0.3\% and 3.7\% more energy for each 1\% gain in image quality. Outside this range, the AE overtakes it when quality barely counts ($k < 0.3$, fixed budget) and DDPM when quality counts far more than energy ($k > 3.7$, quality target). Below DCGAN, the order of the models changes between the budgets. The reason is that QpJ falls as training continues: energy keeps growing, while FID improves more and more slowly. Each model's QpJ is 1.2 to 5.4$\times$ higher at the earlier of its two measured points, so a model that stops early scores higher. Under the quality target, DDPM stops after two epochs, while the VAE stops after about 37, later than under the fixed budget. DDPM therefore moves above the VAE, and WGAN-GP and the AE swap places. Counting the final sampling has a smaller effect, bringing DDPM level with the VAE. A QpJ ranking is therefore meaningful only with its training budget.

\rqanswer{RQ3}{The best-quality model is not necessarily the most efficient. DCGAN offers the best trade-off between quality and energy across both training budgets and a wide range of quality weights. DDPM achieves the best FID but has an order of magnitude lower QpJ. The ranking of remaining models, however, depends on when it is scored, as QpJ declines with continued training. Thus, QpJ comparisons are meaningful only at a stated training budget.}
\section{Discussion}
\label{sec:discussion}

We set out to measure how much energy five representative image generation models consume and whether the proxies commonly used in its place reflect it. The largest differences in energy come from network differences and how often a network runs, while the training paradigm adjusts it within a shared network (\textbf{RQ1}). Models sharing a network differ modestly in training and barely at inference, whereas the diffusion model, whose larger network runs many times per image, stands apart. Proxies capture this only partly (\textbf{RQ2}). Parameter counts fail to rank the models, while FLOPs rank them correctly but overstate the energy gaps between them, maybe due to GPU underutilization. This agrees with Henderson et al.~\cite{henderson2020towards}, who found that FLOPs track energy within one architecture family but not across architectures, and extends their finding to generative models. Training time, in contrast, tracks energy closely, as power barely changes across models. It also supports the constant-power assumption behind many footprint estimates~\cite{strubell2019energy, luccioni2023estimating}, although only for runs on the same machine. Thus, the choice of proxy should follow its purpose. For example, FLOPs, being independent of the hardware~\cite{schwartz2020green}, suit a first ranking of candidate models, whereas running time on the same machine better estimates how much more energy one model needs than another.

Energy alone, however, does not show what it buys, which relating it to quality reveals (\textbf{RQ3}). The best-quality model may not be the most efficient, as higher quality costs disproportionately more energy. Among the models we studied, a single-pass model, DCGAN, offered the best trade-off. This does not argue against diffusion models, which have overtaken GANs in image quality~\cite{dhariwal2021diffusion} and, in our study, deliver quality that no other model approaches. Their quality is worth its cost when an application needs it, but such a choice is only as reliable as the comparison behind it. In our study, the most efficient model stayed first in every setting, but the order of the others changed with when each was scored and with whether evaluation and sampling were counted. This echoes Lucic et al.~\cite{lucic2018gans}, who found that comparisons of GANs depend on the computational budget, and extends their observation to energy. Thus, an energy figure and the QpJ value derived from it are meaningful together with the protocol that produced it: the measurement tool, the energy scope, and the training budget.

\textbf{For researchers}, our results favor measuring energy over inferring it from model size or FLOPs when the actual value matters. Measured energy should then be reported with the three choices that changed our comparison: the measurement tool, the energy scope, and the training budget, extending Henderson et al.'s~\cite{henderson2020towards} reporting framework. The same applies to QpJ, which should always be stated with its training budget and tested against different weights of quality. When measurement is not possible, FLOPs rank models, while training time on the same hardware better estimates relative energy use. Our findings also bear on how progress in image generation is judged. New models are usually compared by mainly sample-quality metrics such as FID~\cite{dhariwal2021diffusion}, which shows only one side of the trade-off we observed (\textbf{RQ3}). Reporting energy alongside FID, as Schwartz et al.~\cite{schwartz2020green} urged for efficiency in general, would make this cost visible. Similarly, work on faster samplers, which count denoising steps~\cite{song2020denoising}, should report measured energy, since a step's cost depends on the network. Finally, researchers could test whether these patterns hold for larger and latent diffusion models, other datasets, and other hardware, and identify where during training the trade-off is best.

\textbf{For practitioners}, our findings suggest that choosing a generative model can be a design decision with an energy budget, instead of picking the best-scoring model. The required quality should be fixed first, and the least energy-intensive model that meets it should be chosen. In our study, a single-pass model reached our quality target with a small fraction of a diffusion model's energy and ranked first on QpJ. A diffusion model is therefore justifiable when an application needs quality that cheaper models cannot reach. Before committing to a model, a short-term trial on the target hardware can give a better estimate than FLOPs or parameter counts. Finally, measurement tools such as CodeCarbon~\cite{codecarbon} and CodeGreen~\cite{codegreen} would produce more comparable values if they labeled the phases they measure, such as training, evaluation, and sampling, and reported gross energy and the idle baseline separately, since net energy, in our study, differed widely between tools.


\section{Threats to Validity}
\label{sec:threats}

\textbf{\emph{Construct validity}} is threatened by our use of software counters (RAPL and NVML), which exclude fan, power-supply loss, and storage energy, and whose DRAM readings may underestimate memory power on desktop processors. We mitigated this threat by measuring with two tools. They differ by 18--24\% in absolute energy, mostly in GPU readings, for reasons we could not isolate, but rank the models identically. FID is also an imperfect measure of quality: it does not separate fidelity from diversity, and it is biased at small sample sizes~\cite{chong2020effectively}, so we used the same sample size for all models. Finally, because QpJ is one of several ways to combine quality and energy, we also report raw energy and FID and vary the weight of quality. \textbf{\emph{Internal validity}} is threatened by untuned original hyperparameters, which may disadvantage some models~\cite{lucic2018gans}. We kept them so that no model received more tuning than another. DDPM also differs from the other models in both its network and its training method, so we do not attribute its cost to either alone. Checking FID only once per epoch lets models overshoot the quality target, but interpolating between checks showed that this does not change our conclusions. \textbf{\emph{External validity}} is limited by our focus on one dataset at $32\times32$ resolution, one workstation, and the base model of each family. \textbf{\emph{Conclusion validity}} is threatened by the use of only three seeds per configuration. The differences behind our conclusions far exceed the variation across seeds, and where they do not, as for DDPM and the VAE, once final sampling is counted under the quality target, we describe the models as level rather than ranked.
\section{Conclusion}
\label{sec:conclusion}

We presented a controlled comparison of the energy and output quality of five image generation models from three families, measured on the same hardware, data, and evaluation protocol. Energy differs most between networks, while the training paradigm adjusts it within a shared network. Among the common proxies, training time tracks energy most closely on the same hardware. The best-quality model does not have the highest quality per joule (QpJ), and while the model with the highest QpJ stayed first in every setting, the order of the others depended on the training budget and on whether evaluation and sampling energy were counted. We therefore recommend choosing the least energy-intensive model that meets the required quality and reporting energy with its measurement tool, energy scope, and training budget. Future work should extend this comparison to larger and latent diffusion models, other datasets, and other hardware.

\section*{Acknowledgment}
An NSERC Discovery Research Grant partially supported this research.  

\balance
\bibliographystyle{IEEEtran}
\bibliography{refs}

@inproceedings{barba2026beyond,
  title={Beyond {FLOP}s: Energy-Aware Knowledge Distillation for Sustainable {LLM}s on Code-Related Task},
  author={Barba Roque, Enrique and Cruz, Lu{\'\i}s and Panichella, Annibale},
  booktitle={20th International Symposium on Empirical Software Engineering and Measurement (ESEM 2026)},
  pages={22--1},
  year={2026},
  organization={Schloss Dagstuhl--Leibniz-Zentrum f{\"u}r Informatik}
}

@misc{iea2026keyquestions,
  author = {{International Energy Agency}},
  title = {Key Questions on Energy and {AI}: Executive Summary},
  howpublished = {\url{https://www.iea.org/reports/key-questions-on-energy-and-ai/executive-summary}},
  note = {Last accessed: November 2026}
}

@article{patterson2021carbon,
  title={Carbon emissions and large neural network training},
  author={Patterson, David and Gonzalez, Joseph and Le, Quoc and Liang, Chen and Munguia, Lluis-Miquel and Rothchild, Daniel and So, David and Texier, Maud and Dean, Jeff},
  journal={arXiv preprint arXiv:2104.10350},
  year={2021}
}

@article{luccioni2023estimating,
  title={Estimating the carbon footprint of bloom, a 176b parameter language model},
  author={Luccioni, Alexandra Sasha and Viguier, Sylvain and Ligozat, Anne-Laure},
  journal={Journal of machine learning research},
  volume={24},
  number={253},
  pages={1--15},
  year={2023}
}

@inproceedings{luccioni2024power,
  title={Power hungry processing: Watts driving the cost of {AI} deployment?},
  author={Luccioni, Sasha and Jernite, Yacine and Strubell, Emma},
  booktitle={ACM conference on fairness, accountability, and transparency},
  pages={85--99},
  year={2024}
}

@article{schwartz2020green,
  title={Green ai},
  author={Schwartz, Roy and Dodge, Jesse and Smith, Noah A and Etzioni, Oren},
  journal={Communications of the ACM},
  volume={63},
  number={12},
  pages={54--63},
  year={2020},
  publisher={ACM, New York, NY, USA}
}

@article{henderson2020towards,
  title={Towards the systematic reporting of the energy and carbon footprints of machine learning},
  author={Henderson, Peter and Hu, Jieru and Romoff, Joshua and Brunskill, Emma and Jurafsky, Dan and Pineau, Joelle},
  journal={Journal of machine learning research},
  volume={21},
  number={248},
  pages={1--43},
  year={2020}
}

@inproceedings{georgiou2022green,
  title={Green ai: Do deep learning frameworks have different costs?},
  author={Georgiou, Stefanos and Kechagia, Maria and Sharma, Tushar and Sarro, Federica and Zou, Ying},
  booktitle={Proceedings of the 44th international conference on software engineering},
  pages={1082--1094},
  year={2022}
}

@article{berthelot2024estimating,
  title={Estimating the environmental impact of {G}enerative-{AI} services using an LCA-based methodology},
  author={Berthelot, Adrien and Caron, Eddy and Jay, Mathilde and Lef{\`e}vre, Laurent},
  journal={Procedia CIRP},
  volume={122},
  pages={707--712},
  year={2024},
  publisher={Elsevier}
}

@article{lucic2018gans,
  title={Are {GAN}s created equal? a large-scale study},
  author={Lucic, Mario and Kurach, Karol and Michalski, Marcin and Bousquet, Olivier and Gelly, Sylvain},
  journal={NeurIPS},
  volume={31},
  year={2018}
}

@inproceedings{strubell2019energy,
  title={Energy and policy considerations for deep learning in {NLP}},
  author={Strubell, Emma and Ganesh, Ananya and McCallum, Andrew},
  booktitle={ACL},
  pages={3645--3650},
  year={2019}
}

@article{hinton2006reducing,
  title={Reducing the dimensionality of data with neural networks},
  author={Hinton, Geoffrey E and Salakhutdinov, Ruslan R},
  journal={Science},
  volume={313},
  pages={504--507},
  year={2006},
  publisher={American Association for the Advancement of Science},
  doi={10.1126/science.1127647}
}

@article{elsworth2025measuring,
  title={Measuring the environmental impact of delivering {AI} at Google Scale},
  author={Elsworth, Cooper and Huang, Keguo and Patterson, David and Schneider, Ian and Sedivy, Robert and Goodman, Savannah and Townsend, Ben and Ranganathan, Parthasarathy and Dean, Jeff and Vahdat, Amin and others},
  journal={arXiv preprint arXiv:2508.15734},
  year={2025}
}

@article{goodfellow2014generative,
  title={Generative adversarial nets},
  author={Goodfellow, Ian J and Pouget-Abadie, Jean and Mirza, Mehdi and Xu, Bing and Warde-Farley, David and Ozair, Sherjil and Courville, Aaron and Bengio, Yoshua},
  journal={NeurIPS},
  volume={27},
  year={2014}
}

@article{dhariwal2021diffusion,
  title={Diffusion models beat {GAN}s on image synthesis},
  author={Dhariwal, Prafulla and Nichol, Alexander},
  journal={NeurIPS},
  volume={34},
  pages={8780--8794},
  year={2021}
}

@article{kingma2013auto,
  title={Auto-encoding variational bayes},
  author={Kingma, Diederik P and Welling, Max},
  journal={arXiv preprint arXiv:1312.6114},
  year={2013}
}

@article{radford2015unsupervised,
  title={Unsupervised representation learning with deep convolutional generative adversarial networks},
  author={Radford, Alec and Metz, Luke and Chintala, Soumith},
  journal={arXiv preprint arXiv:1511.06434},
  year={2015}
}

@article{gulrajani2017improved,
  title={Improved training of {W}asserstein {GAN}s},
  author={Gulrajani, Ishaan and Ahmed, Faruk and Arjovsky, Martin and Dumoulin, Vincent and Courville, Aaron},
  journal={NeurIPS},
  volume={30},
  year={2017}
}

@article{ho2020denoising,
  title={Denoising diffusion probabilistic models},
  author={Ho, Jonathan and Jain, Ajay and Abbeel, Pieter},
  journal={NeurIPS},
  volume={33},
  pages={6840--6851},
  year={2020}
}

@inproceedings{ghosh2019variational,
    title={From Variational to Deterministic Autoencoders},
    author={Partha Ghosh and Mehdi S. M. Sajjadi and Antonio Vergari and Michael Black and Bernhard Scholkopf},
    booktitle={ICLR},
    year={2020}
}

@inproceedings{liu2015celeba,
  title={Deep learning face attributes in the wild},
  author={Liu, Ziwei and Luo, Ping and Wang, Xiaogang and Tang, Xiaoou},
  booktitle={ICCV},
  pages={3730--3738},
  year={2015}
}

@article{mattson2020mlperf,
  title={Mlperf training benchmark},
  author={Mattson, Peter and Cheng, Christine and Diamos, Gregory and Coleman, Cody and Micikevicius, Paulius and Patterson, David and Tang, Hanlin and Wei, Gu-Yeon and Bailis, Peter and Bittorf, Victor and others},
  journal={MLSys},
  volume={2},
  pages={336--349},
  year={2020}
}

@article{song2020denoising,
  title={Denoising Diffusion Implicit Models},
  author={Song, Jiaming and Meng, Chenlin and Ermon, Stefano},
  journal={arXiv preprint arXiv:2010.02502},
  year={2020}
}

@inproceedings{coleman2017dawnbench,
  title     = {{DAWNBench}: An End-to-End Deep Learning Benchmark and Competition},
  author    = {Coleman, Cody and
               Narayanan, Deepak and
               Kang, Daniel and
               Zhao, Tian and
               Zhang, Jian and
               Nardi, Luigi and
               Bailis, Peter and
               Olukotun, Kunle and
               R{\'e}, Chris and
               Zaharia, Matei},
  booktitle = {NIPS Workshop on Machine Learning Systems},
  year      = {2017},
  address   = {Long Beach, CA, USA}
}

@article{heusel2017gans,
  title= {{GAN}s trained by a two time-scale update rule converge to a local nash equilibrium},
  author={Heusel, Martin and Ramsauer, Hubert and Unterthiner, Thomas and Nessler, Bernhard and Hochreiter, Sepp},
  journal={NeurIPS},
  volume={30},
  year={2017}
}

@misc{codecarbon,
  author       = {Benoit Courty and
                  Amine Saboni and
                  Iñigo Imaz Chacón and
                  Sasha Luccioni and
                  Victor Schmidt and
                  Boris Feld and
                  David Berenstein and
                  Jérémy Lecourt and
                  Mathilde Léval and
                  Luis Blanche and
                  Marion Coutarel and
                  Alexis Bogroff and
                  Patrick Lloret and
                  {The CodeCarbon contributors}},
  title        = {CodeCarbon: Estimate and track carbon emissions from computing},
  publisher    = {Zenodo},
  year         = {2025},
  version      = {3.3.2},
  doi          = {10.5281/zenodo.4658424},
  url          = {https://doi.org/10.5281/zenodo.4658424}
}

@inproceedings{codegreen,
  title={Code{G}reen: Towards Improving Precision and Portability in Software Energy Measurement},
  author={Rajput, Saurabhsingh and Sharma, Tushar},
  booktitle={FSE},
  pages={247--251},
  year={2026}
}

@article{desislavov2023trends,
  title={Trends in {AI} inference energy consumption: Beyond the performance-vs-parameter laws of deep learning},
  author={Desislavov, Radosvet and Mart{\'\i}nez-Plumed, Fernando and Hern{\'a}ndez-Orallo, Jos{\'e}},
  journal={Sustainable Computing: Informatics and Systems},
  volume={38},
  pages={100857},
  year={2023},
  publisher={Elsevier}
}

@inproceedings{dehghani2021efficiency,
  title={The efficiency misnomer},
  author={Dehghani, Mostafa and Arnab, Anurag and Beyer, Lucas and Vaswani, Ashish and Tay, Yi},
  booktitle={ICLR},
  year={2022}
}

@article{de2023growing,
  title={The growing energy footprint of artificial intelligence},
  author={De Vries, Alex},
  journal={Joule},
  volume={7},
  number={10},
  pages={2191--2194},
  year={2023},
  publisher={Elsevier}
}

@inproceedings{szegedy2016rethinking,
  title={Rethinking the inception architecture for computer vision},
  author={Szegedy, Christian and Vanhoucke, Vincent and Ioffe, Sergey and Shlens, Jon and Wojna, Zbigniew},
  booktitle={CVPR},
  pages={2818--2826},
  year={2016}
}

@inproceedings{david2010rapl,
  title={{RAPL}: Memory power estimation and capping},
  author={David, Howard and Gorbatov, Eugene and Hanebutte, Ulf R and Khanna, Rahul and Le, Christian},
  booktitle={Proceedings of the 16th ACM/IEEE international symposium on Low power electronics and design},
  pages={189--194},
  year={2010}
}

@misc{nvml,
  author       = {NVIDIA},
  title        = {{NVIDIA} {M}anagement {L}ibrary ({NVML})},
  howpublished = {\url{https://developer.nvidia.com/management-library-nvml}},
  note         = {Last accessed: November 2026}
}

@inproceedings{jay2023experimental,
  title={An experimental comparison of software-based power meters: focus on CPU and GPU},
  author={Jay, Mathilde and Ostapenco, Vladimir and Lef{\`e}vre, Laurent and Trystram, Denis and Orgerie, Anne-C{\'e}cile and Fichel, Benjamin},
  booktitle={IEEE/ACM 23rd International Symposium on Cluster, Cloud and Internet Computing (CCGrid)},
  pages={106--118},
  year={2023}
}

@misc{techspot2080super,
  author       = {{TechSpot}},
  title        = {Nvidia GeForce RTX 2080 Super Specifications},
  howpublished = {\url{https://www.techspot.com/specs/gpu/205884-nvidia-geforce-rtx-2080-super.html}},
  note         = {Last accessed: November 2026}
}

@inproceedings{castano2023exploring,
  title={Exploring the carbon footprint of hugging face's ml models: A repository mining study},
  author={Casta{\~n}o, Joel and Mart{\'\i}nez-Fern{\'a}ndez, Silverio and Franch, Xavier and Bogner, Justus},
  booktitle={ESEM},
  pages={1--12},
  year={2023}
}

@inproceedings{hindle2014greenminer,
  title={Greenminer: A hardware based mining software repositories software energy consumption framework},
  author={Hindle, Abram and Wilson, Alex and Rasmussen, Kent and Barlow, E Jed and Campbell, Joshua Charles and Romansky, Stephen},
  booktitle={MSR},
  pages={12--21},
  year={2014}
}

@article{chowdhury2019greenscaler,
  title={Greenscaler: training software energy models with automatic test generation},
  author={Chowdhury, Shaiful and Borle, Stephanie and Romansky, Stephen and Hindle, Abram},
  journal={Empirical Software Engineering},
  volume={24},
  number={4},
  pages={1649--1692},
  year={2019}
}

@inproceedings{chong2020effectively,
  title={Effectively unbiased fid and inception score and where to find them},
  author={Chong, Min Jin and Forsyth, David},
  booktitle={CVPR},
  pages={6069--6078},
  year={2020},
  organization={IEEE}
}

@inproceedings{chowdhury2016characterizing,
  title={Characterizing energy-aware software projects: Are they different?},
  author={Chowdhury, Shaiful Alam and Hindle, Abram},
  booktitle={Proceedings of the 13th International Conference on Mining Software Repositories},
  pages={508--511},
  year={2016}
}

@inproceedings{chowdhury2016client,
  title={Client-side energy efficiency of HTTP/2 for web and mobile app developers},
  author={Chowdhury, Shaiful Alam and Sapra, Varun and Hindle, Abram},
  booktitle={2016 IEEE 23rd international conference on software analysis, evolution, and reengineering (SANER)},
  volume={1},
  pages={529--540},
  year={2016},
  organization={IEEE}
}

@inproceedings{chowdhury2019greenbundle,
  title={Greenbundle: an empirical study on the energy impact of bundled processing},
  author={Chowdhury, Shaiful Alam and Hindle, Abram and Kazman, Rick and Shuto, Takumi and Matsui, Ken and Kamei, Yasutaka},
  booktitle={2019 IEEE/ACM 41st International Conference on Software Engineering (ICSE)},
  pages={1107--1118},
  year={2019},
  organization={IEEE}
}

@article{chowdhury2018exploratory,
  title={An exploratory study on assessing the energy impact of logging on android applications},
  author={Chowdhury, Shaiful and Di Nardo, Silvia and Hindle, Abram and Jiang, Zhen Ming},
  journal={Empirical Software Engineering},
  volume={23},
  number={3},
  year={2018},
}

@article{cruz2019catalog,
  title={Catalog of energy patterns for mobile applications},
  author={Cruz, Luis and Abreu, Rui},
  journal={Empirical software engineering},
  volume={24},
  number={4},
  pages={2209--2235},
  year={2019},
  publisher={Springer}
}

\end{document}